\documentclass[10pt,twocolumn,letterpaper]{article}

\usepackage[pagenumbers]{cvpr} 

\usepackage{microtype}

\newcommand{\slot}[1]{(#1)}
\newcommand{\Aps}{A_{p,s}}
\newcommand{\rhat}{\hat{r}}
\newcommand{\gapsym}{\Delta_{\mathrm{gap}}}

\definecolor{cvprblue}{rgb}{0.21,0.49,0.74}
\usepackage[pagebackref,breaklinks,colorlinks,allcolors=cvprblue]{hyperref}
\hypersetup{pdftitle={Sparse Hotspot Readouts for Early Seed Triage in Text-to-Video Diffusion},
            pdfauthor={Nannan Shi}}

\def\confName{CVPR}
\def\confYear{2027}

\title{Sparse Hotspot Readouts for Early Seed Triage in Text-to-Video Diffusion}

\author{Nannan Shi\\
\texttt{shinannan321@gmail.com}}

\begin{document}
\maketitle
\begin{abstract}
Text-to-video (T2V) diffusion models exhibit large seed-dependent quality
variation, and the standard best-of-$N$ workflow draws many seeds per prompt
only to discard most of them after full generation. We ask whether the model's
own early cross-attention already reveals which candidate seeds are worth
continuing. Our key finding is that early cross-attention contains a sparse,
localized signal: a small number of \emph{(analysis level, branch, step,
layer)} hotspots in the first denoising steps expose attention entropy and
dispersion patterns that correlate with final seed quality. We turn this
observation into a lightweight seed-selection method. Given a pool of seeds for
the same prompt, we run only an early two-step probe, extract scalar statistics
from the four discovered hotspots, and use a ridge readout to decide which
seeds should continue to full generation. On Wan2.1-T2V-1.3B, evaluated on 91
unseen prompts of the VBench overall-consistency suite with 20 seeds per prompt,
the readout consistently separates selected from rejected seeds, yielding
positive gaps in our per-clip embedding-distance target on both held-out prompts
and the full VBench-scale evaluation ($+128.6$, 95\% CI $[-233,+487]$ at top-1
keep). Under
an identical two-step probe budget, seed-selection rules transferred from four
published mechanisms all land below a permutation-based random reference.
Coupled with Wan2.1's native \texttt{stop\_after\_step} hook, the method saves
79.7\% wall-clock time in a two-GPU deployment while operating as a
population-level soft pruner. These results suggest that early internal
attention can serve as a practical pre-generation signal for reducing wasted
compute in video generation.
\end{abstract}

\section{Introduction}
\label{sec:intro}

A common workflow for text-to-video (T2V) generation is to sample $N$ random
seeds for the same prompt, run the full diffusion process on all $N$, and keep
the best one. Because the unit cost of one Wan2.1-T2V-1.3B~\cite{wan2025} clip is
dozens of GPU-seconds and short clips show order-of-magnitude variation in our
per-clip quality target across seeds, the wasted compute on rejected seeds
dominates: an $N=20$ pool draws roughly $19/20$ of total GPU-time to be
discarded. The economics of best-of-$N$ in T2V are unforgiving: at our setting
(12 denoise steps, $832\times480$, 17 frames, ${\sim}5$ GPU-seconds per clip on
an H800), a 92-prompt VBench pass~\cite{vbench} discards ${\sim}2.6$ GPU-hours
of compute. Reducing this overhead by triaging the seed pool \emph{before} full
sampling is an implicit goal of recent autoregressive T2V
designs~\cite{diffusionforcing,selfforcing,rollingforcing,causvid,framepack} and
long-context video world models~\cite{moc,lcssvwm,longlive}.

Pre-generation candidate triage has been studied from several directions.
Early-timestep zero-shot candidate selection is established for
instruction-guided image editing~\cite{refA}; candidate search over initial
noises with verifier-guided pruning during generation is established in T2V
test-time scaling~\cite{refB}; keeping the top-$k$ candidates by
partial-trajectory scores is a special case of the intermediate-reward
resampling framework of~\cite{refD}; and the large seed-dependent quality
variance that motivates all of this is systematically documented
in~\cite{refE,refF}. We do not claim priority over this line of work, and we do
not offer keep-top-$k$ as a contribution.

What we retain as our position is narrower and is defined by what the decision
is allowed to look at. We ask whether seed triage in T2V can be driven
\emph{solely by scalars read out of the generator's own early cross-attention},
with no external verifier, no modification of the initial noise, and no full
decode before the decision is made. Section~\ref{sec:related} places the seven
closest works on five axes that make this difference explicit.

\paragraph{Why this is non-trivial.}
Attention is appealing as a candidate early signal: it is computed natively at
every denoise step, it carries semantically meaningful structure
(Prompt-to-Prompt~\cite{p2p}, DAAM~\cite{daam}), and streaming architectures
identify ``attention sinks''~\cite{sinks} that concentrate disproportionate
predictive value in a small subspace. The hypothesis we test is therefore
narrow: a small number of \emph{(branch, step, layer)} slots in the
cross-attention tensor of Wan2.1-T2V-1.3B, computed in the first 1--2 denoise
steps, should carry enough information to rank an $N=20$ seed pool. The
obstacles are real: the within-prompt distribution of our target spans
5{,}000--12{,}000 with substantial within-rank noise; attention statistics that
correlate with the target on a few pilot prompts may track prompt content rather
than universal seed quality; and the target itself is a per-clip embedding
distance to the I3D feature statistics of UCF-101 (Sec.~\ref{sec:target})
rather than a measure of prompt fidelity~\cite{fvd}.

\paragraph{Approach and contributions.}
We treat seed selection as an internal attention readout problem rather than a
post-generation ranking problem. Instead of fully generating every candidate
video and scoring the completed clips, we probe each seed for only the first two
denoising steps and ask whether the model's own cross-attention dynamics already
reveal which seeds are worth continuing. Concretely:

\begin{enumerate}
\itemsep0.15em
\item \textbf{An empirical finding.} Seed quality is partially encoded in a
  small number of sparse attention hotspots, localized by CFG branch, denoising
  step, and transformer layer: four slots out of $720$ candidates suffice
  (Sec.~\ref{sec:headline}).
\item \textbf{A lightweight triage pipeline.} Eleven scalar
  entropy/dispersion/extreme statistics at the discovered hotspots feed a sparse
  ridge readout that ranks sibling seeds of the same prompt. On the 92-prompt
  VBench overall-consistency suite with 20 seeds per prompt, it reaches a
  $+128.6$ selected-vs-rejected gap (95\% CI $[-233,+487]$) with one training
  prompt and $+210.8$ with a 20-prompt training pool, against a
  permutation reference of $+1.4$ $[-355,+345]$.
\item \textbf{A comparison under one protocol.} We implement the strongest
  seed-selection rule consistent with each of~\cite{refA,refC,refE,refF} and run
  all of them under the identical two-step probe budget, the same 92 held-out
  prompts $\times$ 20 seeds, and the same prompt-normalised metrics
  (Tab.~\ref{tab:transfer}).
\item \textbf{A deployment study.} Coupled with Wan2.1's native
  \texttt{stop\_after\_step} hook, the pipeline stops rejected seeds after the
  cheap probe and saves 79.7\% wall-clock time in a two-GPU deployment.
\item \textbf{An explicit reproducibility audit.} We report the bootstrap
  distribution of the gap, and a scaling study showing that hotspot-identity
  instability is governed by training-pool size rather than by the selection
  rule (Sec.~\ref{sec:repro}).
\end{enumerate}

We release the generated dataset, attention statistics, readout weights,
bootstrap protocol, and hook implementation.

\section{Related Work and Positioning}
\label{sec:related}

\paragraph{Positioning on five axes.}
Table~\ref{tab:axes} places the seven closest works alongside ours on the axes
that determine what a triage decision may observe: generation domain, signal
source, what is selected, whether an external verifier is required, and whether
the initial noise is modified.

Three consequences follow. First,~\cite{refA} establishes early-timestep
zero-shot candidate selection and is the closest conceptual precedent; our
increment relative to it is the signal source (internal cross-attention hotspots
of a video backbone) and the domain, not the idea of deciding early.
Second,~\cite{refB} and~\cite{refD} admit no baseline under a two-step probe,
because both score \emph{generated} content with an external
module (\cite{refB} a VLM verifier, \cite{refD} a reward potential used for
resampling), and no such content exists at step 2 of 12. Needing an external
module is a difference in the operating regime, not in itself a disadvantage: a
verifier can buy a larger margin than an internal prior, so these two are
separated conceptually rather than ranked against us in
Tab.~\ref{tab:transfer}, and a budget-matched quality-vs-cost comparison against
verifier-based selection remains open future work. Third,~\cite{refE,refF}
supply the motivating seed-variance observation, and keep-top-$k$ is subsumed
by~\cite{refD} as intermediate-reward resampling, so neither is claimed here.

\paragraph{On the reading of ISAC~\cite{refC}.}
ISAC is sometimes read as scoring initial seeds by a cross-attention response
score. Its method is instead a training-free guidance objective that first
stabilizes self-attention layouts and then binds cross-attention semantics
within them, and it states that in early denoising steps cross-attention
``cannot reliably carve out these regions'', turning to self-attention for that
purpose. ``Seed'' appears in its text only when citing~\cite{refE}, when
reporting cross-seed stability as an \emph{evaluation}, and when claiming that
it \emph{reduces} seed variance. We nevertheless implement the strongest
ISAC-style seed-selection rule we can derive from its cross-attention response
(Sec.~\ref{sec:transfer}) and report it in Tab.~\ref{tab:transfer}.

\paragraph{T2V diffusion, seed sampling, and efficient generation.}
We instrument Wan2.1-T2V-1.3B~\cite{wan2025} and evaluate on the VBench
overall-consistency prompts~\cite{vbench}. Multi-seed sampling is common in T2V,
but prior work usually studies the denoising schedule or the backbone rather
than the question of \emph{which seed in a prompt's pool should be stopped
early}. Streaming and autoregressive systems such as Diffusion Forcing,
CausVid, Self Forcing, LongLive, Rolling Forcing, and
FramePack~\cite{diffusionforcing,causvid,selfforcing,longlive,rollingforcing,framepack}
reduce cost by changing how clips are generated over time. Our lever is
orthogonal: we spend a fixed two-step probe on every sibling seed, then use an
internal readout to choose which seed receives a full decode. Long-context or
routed-context video models~\cite{moc,lcssvwm} similarly aim to avoid wasted
computation, but across frames or context tokens rather than across random
seeds.

\paragraph{Attention as a predictive signal.}
Prompt-to-Prompt~\cite{p2p} and DAAM~\cite{daam} treat diffusion
cross-attention as an object for editing or interpretation; attention-sink
work~\cite{sinks} suggests that a few attention positions can have
disproportionate downstream influence. We use attention differently: a summary
of early cross-attention is not used to steer the sample, but to predict seed
quality before the full sample exists. This makes stability a first-class
concern, so we report scaling curves and bootstrap variability rather than a
single pilot-set number.

\paragraph{Quality metrics and verifier-style selection.}
Our primary scalar target is a per-clip I3D embedding distance computed with the
FVD machinery~\cite{fvd} (protocol in \cref{sec:target}), with CLIP
criteria~\cite{clip} as secondary checks. Methodologically, our pipeline is
close to early-exit and verifier-style selection: DeeBERT~\cite{deebert} exits
once an intermediate head is confident, and best-of-$N$
methods~\cite{bon,verifiers} rank candidate outputs with a scorer; learned
preference rewards such as~\cite{refG} are the strongest version of such a
scorer. The distinction is that our scorer observes only the first two denoise
steps and prunes the pool before most compute has been spent. Fast diffusion
samplers~\cite{dpmsolver,dpmsolverpp,lcm,ddim,consistency}, speculative
decoding~\cite{specdec}, and token sparsification~\cite{tome,dynamicvit} are
complementary acceleration mechanisms composable with seed-level triage.

\paragraph{Intermediate diffusion features and reproducibility.}
Diffusion Hyperfeatures~\cite{hyperfeatures} and noise-initialisation studies
such as FreeNoise and FreeInit~\cite{freenoise,freeinit} support the broader
view that intermediate diffusion states and seeds carry meaningful signal.
Unlike methods that modify the initial noise~\cite{refF} or learn a new sampler,
we leave the generator unchanged and only decide which member of a fixed seed
pool continues. We audit the signal with bootstrap resampling~\cite{bootstrap}:
at small training-prompt counts, exact hotspot locations vary, but the
selected-vs-rejected gap remains positive in expectation. This is why we frame
the method as a population-level soft pruner and separate engineering savings
from quality gains.

\section{Problem Formulation}
\label{sec:formulation}

\paragraph{Notation.}
\Cref{tab:notation} defines every symbol with its Wan2.1-T2V-1.3B value; each is
also defined at first use in the text.

\begin{table}[t]
\centering
\footnotesize
\setlength{\tabcolsep}{3pt}
\begin{tabular}{@{}lll@{}}
\toprule
Symbol & Meaning & Value here \\
\midrule
$T$ & total denoise steps & 12 \\
$t$ & early probe cutoff (steps $0\ldots t{-}1$ observed) & 2 \\
$b$ & CFG branch, $\{\text{cond},\text{uncond}\}\!\mapsto\!\{0,1\}$ & $B{=}2$ \\
\texttt{agg} & derived slot aggregating \emph{both} branches & -- \\
$L$ & transformer layers with cross-attention & 30 \\
$K$ & prompt-token count & prompt-dep. \\
$N$ & seeds per prompt in the candidate pool & 20 / 60 \\
$k$ & seeds kept after triage & 1 / 10 \\
$\Aps$ & logged attention tensor, prompt $p$ seed $s$ & $\mathbb{R}^{t\times B\times L\times K}$ \\
slot & analysis unit $\slot{\ell,b,t,l}$ / $\slot{\ell,\mathtt{agg},t,l}$ & $T{\times}B{\times}L{=}720$ \\
$\ell$ & level: \texttt{step\_layer}, \texttt{layer}, \texttt{diff} & -- \\
$M$ & attention matrix read at one slot & $M\in\mathbb{R}^{R\times K}$ \\
$R$ & row count of $M$; slot-dependent & $1$, $2$, or $t\cdot|b|$ \\
$\rhat(p,s)$ & readout score; lower predicted target $=$ keep & -- \\
\bottomrule
\end{tabular}
\caption{Consolidated notation. $R$ is $1$ for a single-branch step--layer slot,
$2$ for an aggregated slot, and $t\cdot|b|$ at the layer level.}
\label{tab:notation}
\end{table}

Two notational points deserve emphasis. (i) $B=2$ and there is no third branch:
``combined'' in the hotspot discussion denotes the derived \texttt{agg} slot
that aggregates both CFG branches, so every reported hotspot maps back to
$\Aps$. Slots are written $\slot{\ell,b,t,l}$, or $\slot{\ell,\mathtt{agg},t,l}$
when aggregated. (ii) $R$ is not constant; since all eleven statistics are
computed on $M$, its row count determines what each statistic means, and the
three cases are given in Tab.~\ref{tab:notation}.

\paragraph{Objective.}
Given a prompt $p$ and a candidate seed pool $S_p=\{s_1,\ldots,s_N\}$, each seed
produces a final video $v(p,s)$ with target score $q(p,s)$; lower is better.
During early generation up to cutoff $t$ we observe
\begin{equation}
\Aps \in \mathbb{R}^{t\times B\times L\times K},
\end{equation}
indexed by step, classifier-free-guidance branch, transformer layer, and a
token-level summary. We learn $g_\theta(\Aps)\!\to\!\rhat(p,s)$ such that the
top-$k$ seeds under $\rhat$ have a lower true target than the rejected seeds.
Hotspots and readout weights are chosen using \emph{only} the training run(s);
held-out VBench prompts are never seen during selection. The evaluation is
prompt-normalized: all comparisons are made within a prompt's seed pool, so the
readout is not rewarded for preferring intrinsically easy prompts. For a keep
set $\mathcal{K}_p\subset S_p$, our primary number is
\begin{equation}
\gapsym = \mathbb{E}_{s\notin\mathcal{K}_p}\,q(p,s)
        - \mathbb{E}_{s\in\mathcal{K}_p}\,q(p,s),
\end{equation}
averaged across prompts. Positive values mean the early readout keeps seeds
whose final videos score lower (better) than the discarded seeds. This objective
matches deployment better than global rank correlation: the system only needs to
choose which siblings of the same prompt survive the cheap probe.

\section{Method}
\label{sec:method}

\begin{figure*}[t]
\centering
\includegraphics[width=0.78\linewidth]{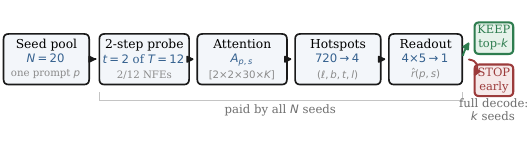}
\caption{Early seed triage pipeline. For each prompt the system samples a seed
pool but runs only the first two of twelve denoising steps for every seed.
Scalar statistics at four cross-attention hotspots feed a ridge readout that
ranks the seeds; only the kept seeds receive a full decode. Shapes above each
stage give the tensor the stage consumes.}
\label{fig:overview}
\end{figure*}

\Cref{fig:overview} is the method overview: the pipeline reads left to right,
from the seed pool and the two-step probe, through slot selection, statistic
extraction and the ridge readout, to the keep/stop decision, with tensor shapes
annotated at each stage.

\subsection{Attention Logging}
We instrument every cross-attention layer of Wan2.1-T2V-1.3B and dump a
per-token mean weight vector per (step, layer, branch). The full tensor has
shape $[T,2,L,K]$ with $T=12$, $L=30$, and $K$ the prompt-token count; the probe
reads only the slice with step $<t=2$.

\subsection{Hotspot Discovery}
On the training run(s) we compute the Pearson correlation $r(a,q)$ between each
scalar attention feature $a$ and the final target $q$ over every
$\slot{\ell,b,t,l}$ slot, rank slots by $|r|$, and deduplicate by slot. Two
selection regimes are compared:
\begin{itemize}
\itemsep0.1em
\item \textbf{Full-trace top-$k$:} take the top-$k$ slots globally.
\item \textbf{Early-only top-$k$:} restrict to slots with step $<2$ (or
  $\ell=\texttt{layer}$, aggregated over step $<2$), then take the top-$k$.
\end{itemize}
The early-only variant is the central method studied here, because only it can
be evaluated before generation completes.

\subsection{Feature Families}
At each hotspot we read $M\in\mathbb{R}^{R\times K}$ and compute eleven scalar
statistics in three groups (spike, dispersion, extreme). We compare two
practical subsets:
\begin{itemize}
\itemsep0.1em
\item \textbf{core (5-d):} top-1 spike, row dispersion, 99th-percentile mass,
  maximum mass, and token-mean standard deviation.
\item \textbf{all-stats (11-d):} the full feature family.
\end{itemize}
The scalarization is intentional. It avoids fitting on raw spatial attention
maps when the training pool is only tens of prompts, and it makes the selected
readout inspectable: after training, each active dimension can be traced back to
a concrete branch, denoise step, layer, and statistic. This helps distinguish a
reproducible hotspot signal from a prompt-specific visual artifact.

\subsection{Readout Fitting}
The deployed readout is deliberately small. After choosing the top hotspots, we
standardize each scalar feature using the training pool and fit a ridge
regressor to predict the final target. Ridge is preferable at this scale because
it exposes the sign and magnitude of each hotspot feature and is less prone to
memorizing the 20-seed training prompt than an MLP. For comparison we also
evaluate a logistic above-vs-below-median classifier, a two-layer MLP, a random
baseline, and a seed-id prior. The seed-id prior ranks each integer seed by its
average training-prompt quality and tests whether some seeds are universally
good; its failure at VBench scale is a useful sanity check.

\subsection{Seed Selection Policy}
For each prompt we (1) run all candidate seeds up to cutoff $t=2$; (2) score
each seed with the ridge readout; (3) keep the $k$ lowest predicted scores.
Compute saving is reported separately. Unless stated otherwise, top-1 keep is
the strict online setting and top-10 keep the softer population-pruning
setting. The latter matters because a pool can contain several visually similar
good candidates: a readout may reliably keep the good subset even when it does
not identify the unique oracle seed. All decisions are made \emph{within} the
seed pool of one prompt; we never compare raw scores across prompts, because
prompt difficulty dominates the absolute scale.

\section{Experiments}
\label{sec:exp}

This section asks whether the sparse hotspot signal survives realistic
evaluation: held-out prompts, larger VBench-scale prompt sets, alternative
readouts, baselines transferred from prior mechanisms, hotspot reproducibility
under training-pool scaling, targets beyond the primary one, and online early
stopping.

\subsection{Setup}
\label{sec:setup}

\begin{figure*}[t]
\centering
\includegraphics[width=\columnwidth]{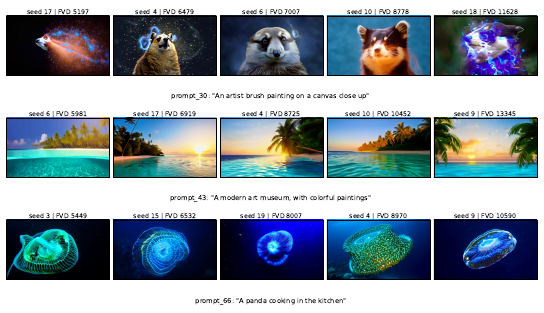}
\caption{Within-prompt seed variance. Three VBench prompts are shown with five
seeds each (left-to-right by ascending per-clip target). The prompt text is
under each row.}
\label{fig:seedvar}
\end{figure*}

We use Wan2.1-T2V-1.3B at $832\times480$, 12 denoise steps, classifier-free
guidance scale 6. The single-prompt training run uses one prompt and 20 seeds.
We evaluate on four cross-prompt test sets of increasing size
(\cref{tab:scales}). The VBench-scale run holds out the prompt used for hotspot
discovery, leaving 91 unseen prompts for the main top-1 table. The 20-prompt
training experiment uses a disjoint 20-prompt test split from the same list.
In all cases generation settings, target extraction, and resolution are fixed;
only the seed-selection rule changes, which makes the reported gaps attributable
to seed triage rather than to sampler or decoding changes.
\Cref{fig:seedvar} shows the per-seed variance the readout ranks: within one
prompt the spread across 20 seeds is large enough that best-vs-median-vs-worst
visibly changes the perceptual content of the clip, not only its score.

\begin{table}[t]
\centering
\footnotesize
\begin{tabular}{@{}lccc@{}}
\toprule
Set & P & S & Videos \\
\midrule
v1 &  4 &  5 &    20 \\
v2 & 14 & 10 &   140 \\
v3 & 24 & 10 &   240 \\
VB & 92 & 20 & 1{,}840 \\
\bottomrule
\end{tabular}
\caption{Test-set scales. P $=$ prompts, S $=$ seeds; v1/v2/v3 are the pilot,
extended and hand-set splits; VB $=$ VBench.}
\label{tab:scales}
\end{table}

agraph{Metrics.}
\emph{Gap} is $q_{\text{rej}}-q_{\text{sel}}$, so positive values mean the kept
seed scores better than the discarded population; this is the primary deployment
metric. \emph{Win} is the aggregate selected-vs-rejected win rate and
\emph{Pair} the same idea over all selected--rejected pairs; both have a random
reference of $0.5$. \emph{H@1} asks whether the selected seed is the oracle best
seed for that prompt, and \emph{recall@$k$} whether the oracle seed is inside the
kept top-$k$. \emph{Spearman} and \emph{Kendall} measure within-prompt rank
agreement after orienting the score so that larger is better. Baselines are
random selection (gap $=0$ in expectation) and a seed-id prior that memorizes
which integer seeds looked good during training. All numbers carry a 95\%
bootstrap CI over prompts; the random reference is a 2{,}000-permutation
unbiased reference, and the ``Ours'' row reuses stored predictions without
refitting.

\subsection{Supervision Target: Full Protocol}
\label{sec:target}

The target is computed with cd-fvd 0.1.1, I3D features, UCF-101 precomputed
reference statistics, resolution 128, and 16 frames sampled uniformly per clip,
with the generated side supplied \textbf{one clip at a time}. FVD is the video
counterpart of FID; with a single clip the generated-side covariance vanishes
and the value reduces to
\begin{equation}
\lVert x-\mu_{\text{ref}}\rVert^2 + \operatorname{tr}(\Sigma_{\text{ref}}),
\label{eq:perclip}
\end{equation}
whose constant offset accounts for the 5{,}000--12{,}000 range. We therefore
state plainly, at first use and throughout, that our per-seed target is a
\textbf{deterministic per-clip I3D embedding distance to the UCF-101 reference
mean}, not a two-distribution metric: the induced within-prompt ranking is
driven by proximity to that mean. For completeness we also report the
distribution-level FVD of our generations, $1508.6$ (independent run $1486.3$),
versus a median per-clip value of $7291.9$.

This has a consequence we accept explicitly rather than argue away: hotspot
selection, the ridge readout, and every reported gap are fitted to that per-clip
quantity, whose status as a quality criterion for VBench prompts is not
established by this paper. Section~\ref{sec:clip} reports the same rule under
three CLIP criteria; all three intervals contain zero, one of them negative.
Establishing the readout against VBench dimensions or learned preference targets
such as~\cite{refG} is the main open item (Sec.~\ref{sec:limits}).

\subsection{Comparison with Transferred Mechanisms}
\label{sec:transfer}

To make the increment assessable we implemented the strongest seed-selection
rule consistent with each cited mechanism and ran all of them on one protocol:
an \emph{ISAC-style}~\cite{refC} cross-attention response over content tokens
(training-free; \texttt{min} and \texttt{mean} variants); an
\emph{\cite{refA}-style} zero-shot early-timestep rule using one fixed statistic
with no fitting; and an \emph{\cite{refE,refF}-style} seed/noise prior. All
share the two-step probe budget, the 92 held-out prompts $\times$ 20 seeds, and
identical prompt-normalised metrics; scores are oriented so that lower means
keep.

\begin{table}[t]
\centering
\footnotesize
\begin{tabular}{@{}lrr@{}}
\toprule
Selection rule & Gap & 95\% CI \\
\midrule
\textbf{Ours (sparse hotspot ridge)} & $\mathbf{+128.6}$ & $[-233,+487]$ \\
ISAC-style X-attn response (min)     & $-422.9$ & $[-878,-18]$ \\
ISAC-style X-attn response (mean)    & $-76.1$  & $[-487,+254]$ \\
\cite{refA}-style zero-shot entropy  & $-346.9$ & $[-748,+29]$ \\
\cite{refA}-style zero-shot spike    & $-163.0$ & $[-549,+210]$ \\
\cite{refE,refF}-style seed prior    & $-292.4$ & $[-675,+73]$ \\
\midrule
Oracle (upper bound)                 & $+2312.4$ & $[+2128,+2505]$ \\
Random ref.\ (2{,}000 perm.)         & $+1.4$    & $[-355,+345]$ \\
\bottomrule
\end{tabular}
\caption{Transferred-mechanism comparison. Top-1 keep, identical protocol
throughout, 95\% bootstrap CI over prompts.}
\label{tab:transfer}
\end{table}

Every transferred mechanism lands below the random reference, the ISAC-style
\texttt{min} rule with an interval excluding zero. Two caveats are stated with
the table. First, these are \emph{re-implementations} of mechanisms designed for
other domains and other budgets, not the cited systems; the honest reading is
that their mechanism does not transfer to two-step T2V seed triage as
instantiated here, not that the original methods are weaker. Second, our own
interval also contains zero, so Tab.~\ref{tab:transfer} separates our rule from
the transferred ones but does not establish a significant positive gap at
$n_{\text{train}}=1$.

\cite{refB} and~\cite{refD} admit no baseline under a two-step probe: both score
\emph{generated} content with an external module, and none exists at step 2 of
12. They are separated conceptually (Sec.~\ref{sec:related}); a budget-matched
quality-vs-cost curve against a verifier-based selector is future work.

\subsection{Headline Result and Where the Signal Lives}
\label{sec:headline}

\begin{table}[t]
\centering
\footnotesize
\begin{tabular}{@{}lrrrr@{}}
\toprule
Variant & Gap & Win & H@1 & Pair \\
\midrule
\textbf{E2T4C} & $\mathbf{+128.6}$ & 0.525 & 0.065 & 0.513 \\
T2C            & $+84.7$  & 0.553 & 0.109 & 0.498 \\
Random         & $0.0$    & 0.500 & 0.050 & 0.500 \\
T1C            & $-100.3$ & 0.528 & 0.043 & 0.487 \\
E2T8C          & $-101.1$ & 0.510 & 0.033 & 0.513 \\
E2T8A          & $-108.3$ & 0.501 & 0.033 & 0.516 \\
T4C            & $-235.9$ & 0.489 & 0.065 & 0.487 \\
Seed-id prior  & $-292.4$ & 0.461 & 0.043 & 0.495 \\
T8C            & $-379.5$ & 0.470 & 0.054 & 0.491 \\
\bottomrule
\end{tabular}
\caption{Top-1 keep on 91 unseen VBench prompts $\times$ 20 seeds. Gap is
$q_{\text{rej}}-q_{\text{sel}}$; positive is good. E2 $=$ early-c2,
T$k$ $=$ top-$k$, C $=$ core, A $=$ all-stats; an omitted prefix
means auto-train (e.g.\ E2T4C $=$ \texttt{auto\_train\_early\_c2\_top4\_core}).}
\label{tab:headline}
\end{table}

The strongest attention variant in \cref{tab:headline} is the early-c2 top-4
core readout (gap
$+128.6$, win $0.525$, H@1 $0.065$); the next strongest is the full top-2 core
readout at $+84.7$. Variants that aggregate over too many slots (full top-8,
dense early-c2 top-8) underperform at this scale, supporting the claim that the
signal is sparse. The seed-id prior collapses ($-292.4$), confirming that
seed-order priors do not transfer to held-out prompts. Reporting a gap rather
than only H@1 is deliberate: in deployment we care whether the kept seed beats
the rejected population, and exact oracle identification is a harder objective
when many seeds are close. A method can improve the population-level gap with
modest H@1 if it consistently removes bad seeds without always finding the best
one; conversely a high H@1 on a tiny prompt set can be misleading if the gap
disappears at VBench scale. We therefore treat gap, win rate and scaling
behaviour as the main evidence for deployability, with H@1 and recall@$k$
diagnosing distance from an exact best-of-$N$ selector.

\begin{figure}[t]
\centering
\includegraphics[width=0.92\linewidth]{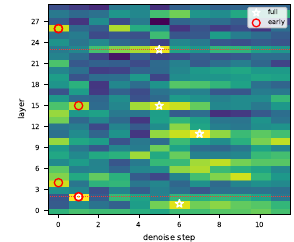}
\caption{Hotspot visualization. Step $\times$ layer Pearson $|r|$ heatmap used
during the training run. Markers highlight the particular hotspots used by the
early readout.}
\label{fig:heatmap}
\end{figure}

\paragraph{Where the signal lives.}
\Cref{fig:heatmap} shows the step $\times$ layer correlation heatmap with the
top-4 hotspots marked. Two of the four sit at (step $=1$, layer $=2$) on the
conditional branch and on the derived \texttt{agg} slot; one at layer 23
aggregated across early steps; one at (step $=0$, layer $=26$). The signal
concentrates in shallow layers at step 1 and in deep-layer aggregates of steps
0--1. That four slots out of the $T{\times}B{\times}L=720$ positions suffice is the
empirical foundation of the ``sparse, hotspot-localized'' claim.

\subsection{Held-Out Prompt Scaling and Pilot-Set Inflation}
\label{sec:scaling}

\begin{figure}[t]
\centering
\includegraphics[width=\columnwidth]{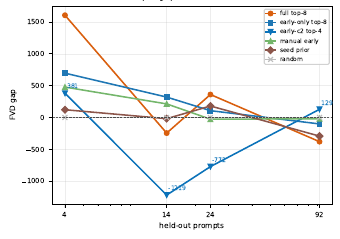}
\caption{Held-out prompt scaling. Top-1 keep gap from 4 to 92 held-out prompts.
Pilot-set inflation is visible for dense full-trace variants, while the early
top-4 core readout is the only rule positive at VBench scale. The
\texttt{manual early} curve is a variant of the original sweep that this paper
does not analyse; it is plotted only so that the sweep is shown in full.}
\label{fig:scaling}
\end{figure}

The same variants behave very differently across test-set sizes
(\cref{fig:scaling}). The most striking effect is in the pilot setting:
\texttt{auto\_train\_top8\_core} reports $+1606$ on a 4-prompt pilot but $-379$
at the 92-prompt scale. We read this as a warning about pilot-set inflation
rather than a contradiction of the central claim: with 4 prompts the test
distribution is dominated by a few prompt-specific signals. Crucially, the
correlation-selected early top-4 core readout is the only rule in this sweep
that is positive at VBench scale, where it reaches $+129$ while the other four
rules fall between $-379$ and the random reference; on
the 14- and 24-prompt splits it is itself strongly negative ($-1219$ and
$-772$), so splits of that size cannot rank rules. All headline gaps in this
paper come from the 92-prompt set.

\subsection{Multi-Prompt Training Scales the Signal}
\label{sec:multiprompt}

We repeat the pipeline with 20 training prompts from the same VBench list and a
disjoint 20-prompt held-out pool. Hotspots are selected by averaging per-prompt
Pearson $|r|$ and fitting three lightweight readouts on the resulting
40-dimensional feature vectors (\cref{tab:multiprompt}).

Ridge is the strongest option; logistic and MLP remain positive but weaker at
this data scale, and the seed-id prior again stays near random, reinforcing that
transferable information is carried by attention geometry rather than by seed
indices. With one training prompt the strongest deployable hotspots sit around
steps 0--1; with 20 training prompts the selected slots shift toward mid-denoise
steps and mid-to-deep layers, and dispersion/entropy summaries become more
important. The gap rises from $+128.6$ to $+210.8$ (\cref{fig:poolscale}), suggesting that
training-pool size is the right scale-up direction.

\subsection{Hotspot Reproducibility under Pool Scaling}
\label{sec:repro}

Bootstrapping a fixed 20-prompt training pool over 10 rounds with the test pool
held fixed and the full pipeline (correlation, top-$k$ selection,
standardization, ridge fit, evaluation) re-run each round gives a top-1 gap with
mean $+132$, standard deviation $317$ and range $[-515,+606]$, placing the
single-split $+210.8$ near the middle of that distribution. The
hotspot-frequency audit (\cref{tab:freq}) explains the variance: across
$10\times8$ top-8 picks most locations are selected once and none appears in
$\geq3$ rounds; widening to top-24 with all statistics yields only five slots
appearing in $\geq3$ rounds.

The stability question actually requires a scaling study: the test set is held
\textbf{fixed} at 20 prompts, training prompts are drawn from the remaining 73,
20 rounds are run per setting, and each round re-runs the full discovery
pipeline including slot selection, so the measured variability covers selection
noise and not only estimator noise. As $n_{\text{train}}$ goes
$5\to10\to20\to40$:

Distinct slots ever selected fall $98\to87\to71\to44$, maximum recurrence rises
$5\to17$, and slots recurring in $\geq5$ of 20 rounds rise $1\to14$
(\cref{tab:poolscale}). The
instability observed at 20 prompts is therefore governed by training-pool size,
not by the selection rule, and exact localization becomes reproducible as the
pool grows. We still avoid presenting
the single-split $+210.8$ as a production accuracy number; the robust conclusion
is that independently re-discovered sparse attention readouts remain positive on
average. A bagged variant that keeps the eight most frequent slot locations
across bootstrap rounds and refits ridge achieves a weak but positive top-2 gap
of $+33$, consistent with \cref{tab:freq}: bagging is starved when few slots
recur at $n_{\text{train}}=20$ and should become more useful at the pool sizes
where high-frequency slots exist.

\subsection{Seed-Pool Extension and Online Early-Stop}
\label{sec:online}

We add 40 new seeds per held-out prompt and evaluate the ridge readout on the
original 20 seeds, the 40 new seeds, and the combined 60-seed pool
(Tab.~\ref{tab:poolext}).

The top-1 gap stays roughly constant at about $+200$ to $+260$ across pool
sizes, so the readout keeps pulling picked seeds below the pool mean as the
candidate pool grows, while exact H@1 stays weak, especially at 60 seeds. We
therefore read the system as a soft population-level filter: it reliably shifts
the retained subset toward better seeds, whereas sharper per-prompt top-1
selection will require a larger training pool or a higher-capacity readout. The
negative top-10 gap on the 40-new-seed subset is also informative: seed-pool
extension is not solved by a monotonic ``keep more seeds'' rule. The combined
pool recovers a strong top-10 gap because the retained subset can draw from both
groups, but the new-only result marks a distribution-shift case where the
current small readout is undertrained.

We then expose Wan2.1's native step-2 stop/callback hook in a two-GPU online
run: all 20 seeds run only the first two denoise steps, the readout scores them,
and only the selected seed is fully generated (Tab.~\ref{tab:online}).

The engineering gain is readout-agnostic; a useful readout improves the seed
that survives this cheap filter. A pairwise logistic readout trained on
attention-feature differences from roughly 67{,}000 in-prompt pairs gives the
same qualitative conclusion: wall-clock saving remains 79.8\%, but per-prompt
best-of-$N$ selection does not improve beyond the ridge baseline---again
pointing at data scale rather than the deployment hook as the bottleneck for
exact top-1 selection.

\Cref{fig:diversity} and \cref{fig:qual} show that selected seeds are not
confined to one visual mode: picks span paintings, robots, animals, portraits
and fireworks, and side-by-side examples show both near-oracle picks and cases
where the oracle is visually plausible but less prompt faithful.

\subsection{Targets Beyond the Per-Clip Distance}
\label{sec:clip}

Table~\ref{tab:clip} evaluates the same rule under three CLIP criteria, on the
same prompts, in within-prompt SD units.

All three intervals contain zero and one point estimate is negative, so transfer
beyond the primary target is at best partial at the current data scale. Under
the same bootstrap protocol with CLIP as the \emph{training} target, the mean gap
is small but positive ($+0.0019\pm0.0024$ CLIP units) with best-H@1 $0.055$
against a random $0.050$. Training directly on VBench dimensions or on
preference targets~\cite{refG} is the stated next step.

\section{Discussion}
\label{sec:discussion}

\paragraph{Why early-step cross-attention carries a sparse signal.}
The readout works best on a small number of $\slot{\ell,b,t,l}$ positions. A
plausible explanation is that early attention already reflects coarse layout
commitments: when token competition is unusually peaked or flat, the final
generation tends to differ from the prompt-pool mean.
This is analogous in spirit to attention sinks, but content-conditioned rather
than fixed by architecture. Note that~\cite{refC} argues early cross-attention
cannot reliably carve out instance regions; our claim is compatible with that,
since we do not ask early cross-attention to localize anything---we only read
scalar summaries of its competition structure and ask whether they rank siblings
of one prompt.

\paragraph{Why the seed-id prior fails.}
A seed-id prior memorizes a prompt pool's accidental seed ordering; there is
nothing universal about a specific integer seed being good. Attention statistics
transfer better because they are conditioned on the prompt and on the partial
generation trajectory. Both headline settings are positive, which indicates a cross-prompt signal
rather than a pilot artifact; they differ in training pool and test set, so they
bound the effect rather than trace a trend, and at $n_{\text{train}}=1$ the
interval still contains zero.

\paragraph{Engineering and quality are separable.}
The stop-after-step hook gives most of the wall-clock saving regardless of the
readout. The readout's job is to add quality on top of that engineering baseline
by deciding which seed survives. This separation is useful operationally: stronger targets or larger training
pools improve the selector without changing the deployment hook, and the method
composes with faster samplers, since seed triage removes bad candidates before
full decoding while sampler acceleration reduces the cost of each surviving
decode.

\paragraph{How to use the readout in practice.}
The conservative policy is a first-stage filter: probe 20--60 seeds for two
steps, keep the top few, then apply a slower prompt-fidelity
verifier~\cite{refB,refG} or a human preview only to that shortlist. This
preserves the wall-clock advantage while reducing the risk that a readout fitted
to an embedding-distance target suppresses a semantically strong seed.

\section{Limitations and Future Work}
\label{sec:limits}

\paragraph{Supervision target.}
Our target is a per-clip I3D embedding distance to the UCF-101 reference mean
(\cref{sec:target}), not a distributional metric and not a validated
human-quality criterion for VBench prompts. Hotspot selection, the readout and
every reported gap are fitted to that quantity, and the alternative targets we
can currently report (three CLIP criteria) all have intervals containing zero.
Re-deriving the readout against VBench dimensions, VLM alignment, or learned
preference rewards~\cite{refG} is the single most important next step, and until
then the quality claim should be read as ``ranks seeds by proximity to the
reference feature mean'', not ``ranks seeds by human-perceived quality''.

\paragraph{Scope: one backbone, one benchmark.}
All experiments use Wan2.1-T2V-1.3B on VBench overall-consistency. This version
broadens scope on data scale (the $5\to40$ training-pool study), on
candidate-pool size (60 seeds), and on quality measure (three CLIP criteria),
but not on architecture: Wan2.1-T2V-14B requires re-instrumented logging and
full regeneration and is the stated next step. A mechanism claimed to read out
from the generator's \emph{own} signals needs two or three architectures or
benchmarks before generality can be asserted, so cross-model generality remains
an open claim rather than a demonstrated one.

\paragraph{Comparison setup.}
\Cref{tab:transfer} compares re-implementations of~\cite{refA,refC,refE,refF}
rather than the cited systems, and~\cite{refB} and~\cite{refD} cannot be
instantiated under a two-step probe at all. Each transferred rule depends on a
slot set, a statistic and a sign convention that we chose, so
\cref{tab:transfer} should be read as evidence that these mechanisms do not
transfer in the form we could give them, not as a refutation of the cited work.
A cost-matched quality-vs-budget curve against verifier-based selection
(\cite{refB,refD,refG}) is needed before claiming that an internal prior is
preferable at any budget.

\paragraph{Hotspot localization and top-1 accuracy.}
Exact slot identities are data-limited at $n_{\text{train}}\leq20$, and H@1
remains close to random throughout, so the method is a population-level soft
pruner rather than a best-of-$N$ oracle. Finally, we deliberately use a simple
ridge readout for interpretability and data efficiency; as evaluation scale
increases, higher-capacity pairwise, listwise or transformer-based selectors may
improve aggressive pruning in quality-sensitive deployments.

\section{Conclusion}
\label{sec:conclusion}

Best-of-$N$ sampling is treated as an unavoidable tax: quality improves by
generating many candidates, but most computation is spent on samples that will
never be used. Our results suggest that early denoising already exposes
actionable evidence about seed quality via cross-attention dynamics, that this
evidence is sparse enough to be read from four of $720$ slots, and that under
an identical two-step budget it outperforms rules transferred from other
regimes.
{
    \small
    \bibliographystyle{ieeenat_fullname}
    \bibliography{main}
}

\clearpage
\setcounter{page}{1}
\maketitlesupplementary

\appendix

\setcounter{figure}{0}
\renewcommand{\thefigure}{S\arabic{figure}}
\setcounter{table}{0}
\renewcommand{\thetable}{S\arabic{table}}

\section{Additional Figures and Tables}
\label{sec:extra}

The floats below are referenced from the main text and are placed here for
space. Their content is unchanged.

\begin{figure}[t]
\centering
\includegraphics[width=\columnwidth]{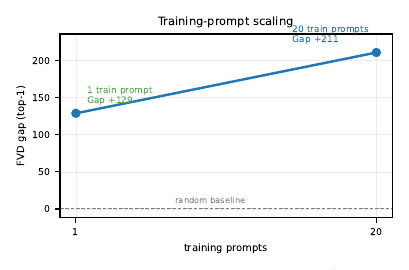}
\caption{Training-pool scaling. Increasing the number of training prompts
increases the top-1 gap from $+129$ to $+211$ on the corresponding held-out
evaluations.}
\label{fig:poolscale}
\end{figure}

\begin{table}[t]
\centering
\footnotesize
\setlength{\tabcolsep}{4pt}
\begin{tabular}{@{}lrrrr@{}}
\toprule
Candidate pool & $|$slots$|$ & $K$ & max-freq & $\geq$3 / $\geq$5 \\
\midrule
step\_layer $+$ layer, core5 & 1170 &  8 & 2 & 0 / 0 \\
$+$ diff, all11             & 2160 &  8 & 2 & 0 / 0 \\
$+$ diff, all11             & 2160 & 16 & 3 & 2 / 0 \\
$+$ diff, all11             & 2160 & 24 & 3 & 5 / 0 \\
\bottomrule
\end{tabular}
\caption{Bootstrap frequency of hotspot positions at $n_{\text{train}}=20$.}
\label{tab:freq}
\end{table}

\noindent\textbf{Review-letter mapping.}
[A]~\cite{refA}, [B]~\cite{refB}, [C]~\cite{refC} (ISAC), [D]~\cite{refD},
[E]~\cite{refE}, [F]~\cite{refF}, [G]~\cite{refG}.

\begin{table}[t]
\centering
\footnotesize
\setlength{\tabcolsep}{4pt}
\begin{tabular}{@{}rrrr@{}}
\toprule
$n_{\text{train}}$ & distinct slots ever selected & max recurrence (of 20) & $\geq5/20$ \\
\midrule
 5 & 98 & 5  & 1 \\
10 & 87 & -- & -- \\
20 & 71 & -- & -- \\
40 & 44 & 17 & 14 \\
\bottomrule
\end{tabular}
\caption{Hotspot reproducibility under training-pool scaling; test set held
fixed at 20 prompts, 20 rounds per setting.}
\label{tab:poolscale}
\end{table}

\begin{table}[t]
\centering
\footnotesize
\begin{tabular}{@{}lrr@{}}
\toprule
CLIP criterion & Gap (SD units) & 95\% CI \\
\midrule
text alignment       & $+0.119$ & $[-0.089,+0.327]$ \\
temporal consistency & $+0.156$ & $[-0.057,+0.356]$ \\
text consistency     & $-0.043$ & $[-0.276,+0.182]$ \\
\bottomrule
\end{tabular}
\caption{Transfer to CLIP-based criteria. All intervals contain zero.}
\label{tab:clip}
\end{table}

\begin{table}[t]
\centering
\footnotesize
\begin{tabular}{@{}lr@{}}
\toprule
Quantity & Value \\
\midrule
mean online seconds / prompt            & 19.8 \\
mean baseline (all 20 seeds full) / prompt & 97.7 \\
mean wall-clock saving                  & 79.7\% \\
mean picked rank (of 20)                & 10.2 (random 10.5) \\
H@1                                     & 0.050 (random 0.050) \\
\# picked $<$ prompt mean               & 11/20 \\
\bottomrule
\end{tabular}
\caption{Real-machine online early-stop with \texttt{stop\_after\_step}.}
\label{tab:online}
\end{table}

\begin{table}[t]
\centering
\footnotesize
\setlength{\tabcolsep}{4pt}
\begin{tabular}{@{}llrrrrr@{}}
\toprule
Pool & $k$ & Gap & Win & H@1 & rec@$k$ & Spear. \\
\midrule
20 orig. &  1 & $+267$ & 0.50 & 0.05 & 0.05  & $+0.11$ \\
20 orig. & 10 & $+452$ & 0.57 & 0.35 & 0.57  & $+0.11$ \\
40 new   &  1 & $+260$ & 0.56 & 0.00 & 0.00  & $-0.01$ \\
40 new   & 10 & $-17$  & 0.48 & 0.10 & 0.225 & $-0.01$ \\
60 comb. &  1 & $+197$ & 0.49 & 0.00 & 0.00  & $+0.05$ \\
60 comb. & 10 & $+403$ & 0.56 & 0.10 & 0.21  & $+0.05$ \\
\bottomrule
\end{tabular}
\caption{Seed-pool extension on held-out prompts.}
\label{tab:poolext}
\end{table}

\begin{figure}[t]
\centering
\includegraphics[width=\columnwidth]{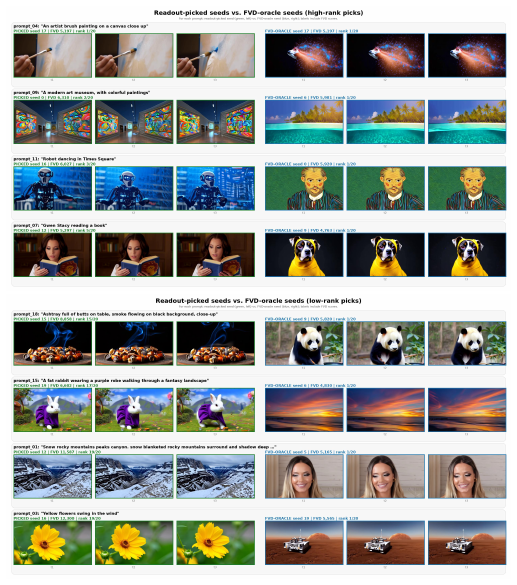}
\caption{Qualitative picked seeds. Top: readout picks that are near the oracle
of the per-clip target. Bottom: cases where the readout-picked seed has a lower
rank under that target but better prompt fidelity, illustrating why
target-only ranking is imperfect.}
\label{fig:qual}
\end{figure}

\begin{figure}[t]
\centering
\includegraphics[width=\columnwidth]{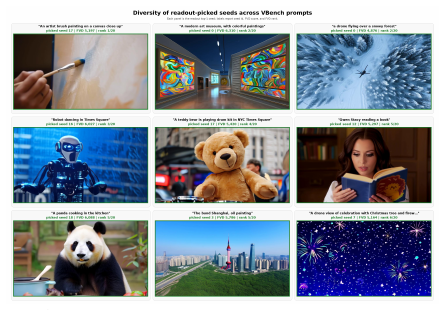}
\caption{Diversity of readout-picked seeds. Nine selected seeds across VBench
prompts. Each panel reports the selected seed, its target value, and its rank.}
\label{fig:diversity}
\end{figure}

\begin{table}[t]
\centering
\footnotesize
\begin{tabular}{@{}lrrrr@{}}
\toprule
Readout & Gap & Win & H@1 & Spearman \\
\midrule
\textbf{ridge} & $\mathbf{+210.8}$ & 0.479 & 0.050 & $+0.102$ \\
MLP            & $+112.4$ & 0.471 & 0.050 & $+0.092$ \\
logistic       & $+63.8$  & 0.458 & 0.000 & $+0.070$ \\
seed-id prior  & $-40.1$  & 0.481 & 0.050 & $+0.001$ \\
random         & $-45.6$  & 0.456 & 0.050 & $-0.071$ \\
\bottomrule
\end{tabular}
\caption{20-prompt train $\to$ 20-prompt test (disjoint splits).}
\label{tab:multiprompt}
\end{table}

\begin{table*}[t]
\centering
\footnotesize
\setlength{\tabcolsep}{4pt}
\begin{tabular}{@{}llllcc@{}}
\toprule
Work & Domain & Signal source & Selection unit & External verifier & Modifies noise \\
\midrule
\cite{refA} & Image editing & Early-timestep statistics, zero-shot & Candidate (seed) & No & No \\
\cite{refB} & T2V & Decoded intermediate content $+$ VLM verifier & Noise branch & Yes & No \\
\cite{refC} & Image, multi-instance & Self-/cross-attention guidance & -- (guidance, not selection) & No & No$^{\dagger}$ \\
\cite{refD} & Diffusion, general & Intermediate reward potential & Particle resampling & Yes (reward) & Resamples \\
\cite{refE} & T2I compositional & Seed-quality statistics across prompts & Reliable seeds & Yes (scoring) & No \\
\cite{refF} & Diffusion & Learned noise predictor & -- & No & Yes \\
\cite{refG} & Image/video & Learned human-preference reward & Output ranking & Yes & No \\
\midrule
\textbf{Ours} & \textbf{T2V} & \textbf{Own early cross-attention scalars} & \textbf{Seed within one prompt's pool} & \textbf{No} & \textbf{No} \\
\bottomrule
\end{tabular}
\caption{Five-axis positioning of the seven closest works and ours.
$^{\dagger}$\cite{refC} guides sampling rather than editing the initial noise.
Our decision observes steps 0--1 of 12 and nothing else: no external verifier,
no noise modification, and no decode before the decision is made.}
\label{tab:axes}
\end{table*}

\section{Open Items}
\label{sec:open}

Two items remain open and are stated as such in \cref{sec:limits} of the main
paper rather than claimed as resolved:
\begin{enumerate}
\itemsep0.15em
\item A budget-matched quality-vs-cost curve against verifier-based selection
  (\cite{refB,refD,refG}). An external verifier may buy a larger margin than an
  internal prior; without the curve we only claim a different operating regime,
  not superiority at a matched budget.
\item A second backbone. Wan2.1-T2V-14B requires re-instrumented attention
  logging and full regeneration of the seed pools; until then all evidence is
  from one backbone and one benchmark.
\end{enumerate}

\end{document}